# Tailrace: Severity-Conditioned Heavy-Tailed Flow Matching for Probabilistic Forecasting of Extreme Troughs in Sleep EEG

**Jayabrata Bhaduri***, **Emre Yusuf**, **Soham Santra**

CapaCloud Corp, Sheridan, Wyoming, USA
* Corresponding author: Jayabrata Bhaduri, ceo@capa.cloud

## Abstract

Generative forecasters for rare events are often given extra structure, such as a topological description of the event, on the assumption that structure helps where data are scarce. We describe Tailrace, a probabilistic forecaster that omits this structure. Tailrace draws the severity of the coming extreme from a regression with a generalised Pareto tail, rescales the signal by that severity, and generates the path by conditional flow matching from Student-t noise. It is the topology-aware forecaster PHINN-2 with its persistent-homology skeleton removed, and it entered a pre-registered study of sleep electroencephalography (EEG) as an ablation. On 38,314 one-second forecasts from 131 participants in six datasets not used for tuning, the registered hypothesis that the skeleton lowers the tail score was not supported: the full model scored 1.4% worse than Tailrace (95% interval +1.0% to +1.8%), with the same sign in all six datasets. In exploratory comparisons, Tailrace had a lower-tail score 5.5% below that of zero-shot TimesFM 3.0 (interval −7.7% to −3.6%) and 4.0% below that of a per-context autoregressive model (−5.2% to −3.0%). The gains are small, TimesFM 3.0 was not trained on our EEG, and Tailrace still gives too little probability to the tail. We explain why a latent skeleton cannot improve an ideal forecast and can harm an estimated one, and review evidence from four domains in which the value of the skeleton varies. We recommend the severity-only model as the default against which topological conditioning should have to prove itself.

## 1. Introduction

Many forecasts matter most when the outcome is extreme. Such outcomes are rare, so a model sees few of them in training, and average accuracy says little about how it handles them. Two responses have become common. One is scale: time-series foundation models are pretrained on very large collections and applied to new series without retraining (Das et al., 2023; Ansari et al., 2024). The other is structure: the model is told something about the form that extreme events take.

The PHINN family of models follows the second route. PHINN conditions a flow-matching generator on Betti curves, which are topological summaries of a series (Yusuf et al., 2026). Its successor PHINN-2 separates the *size* of an event, drawn from an extreme-value model, from its *shape*, described by a skeleton of persistent troughs (Bhaduri, 2026a). Structure of this kind has a cost. It must itself be predicted at forecast time, encoded, and enforced. Whether it repays that cost can be settled only by removing it.

In a pre-registered study of sleep EEG we did so (Bhaduri, 2026b). The version without topology was registered as an ablation, with the expectation that it would do worse. It did better. This paper describes that version as a model in its own right. We call it **Tailrace**, after the channel that carries water away from a mill or turbine: it is a flow model, built for tails.

**On the name and its timing.** The name was chosen by Claude Code, an AI coding assistant, after the results were known (see Disclaimer). In the protocol, the code and the result files the model is "PHINN-2 without topology" or `noK`. No registered hypothesis predicted that it would win. We state which findings are registered and which are exploratory throughout, because presenting a hypothesis formed after the results as if it came before them is a known source of false findings (Kerr, 1998).

The paper makes four contributions:

1. A complete description of Tailrace (Section 3).
2. A review of the work it draws on, from heavy-tailed generative models to topological conditioning and EEG forecasting (Section 2).
3. An argument for why conditioning on a latent skeleton cannot improve an ideal forecast, and how it can harm an estimated one (Section 4).
4. An evaluation on six EEG datasets, separating one registered comparison from exploratory ones (Sections 5 and 6), and a summary of the evidence on topological conditioning across four domains (Section 7).

## 2. Related work

### 2.1 Probabilistic forecasting with generative models

Neural probabilistic forecasting became practical with autoregressive networks that output the parameters of a distribution (Salinas et al., 2017); Benidis et al. (2020) survey the field. Later work replaced the parametric output with a generative model: conditioned normalising flows (Rasul et al., 2020), denoising diffusion (Rasul et al., 2021), score-based imputation (Tashiro et al., 2021), and self-guided diffusion, in which an unconditional model is steered at inference (Kollovieh et al., 2023). Related models generate whole series and do not forecast (Desai et al., 2021; Yuan & Qiao, 2024).

Diffusion models learn to reverse a gradual corruption by noise (Ho et al., 2020; Song et al., 2020). Flow matching instead regresses a velocity field that carries noise to data along prescribed paths (Lipman et al., 2022; Liu et al., 2022; Albergo & Vanden-Eijnden, 2022; Tong et al., 2023). With straight paths, sampling needs few integration steps. The base distribution is also free to be chosen. TSFlow uses this freedom to replace independent Gaussian noise with a Gaussian process that resembles the series (Kollovieh et al., 2024). Tailrace uses it to change the tails of the noise and not its correlation.

### 2.2 Heavy tails in generative models

A generator that is Lipschitz continuous cannot turn light-tailed noise into heavy-tailed data. Jaini et al. (2019) proved this for triangular flows, and the same limit motivates several remedies. The first is a *heavy-tailed base*. Pareto GAN and marginally tail-adaptive flows match the tail index of the noise to that of the data (Huster et al., 2021; Laszkiewicz et al., 2022). Pandey et al. (2024) build diffusion and flow models on multivariate Student-t noise and report better tail estimates on weather fields. Shariatian et al. (2024) use Lévy noise, and Yang Z. et al. (2026) obtain Gaussian, stable and Student-t sources from one random-clock construction. The second remedy is a *transformation of the data*.

Hickling and Prangle (2024) argue that heavy-tailed inputs make networks hard to train and place the tail in a final layer. Pachebat (2026) compresses the data with a logarithm before training with ordinary flow matching. The third is *extreme value theory inside the generator*, as in EV-GAN (Allouche et al., 2022), or conditioning on how extreme a sample should be, as in ExGAN (Bhatia et al., 2020).

Tailrace combines the three. Its base is Student-t, its marginals are mapped to a lighter-tailed scale before training, and its severity variable has a generalised Pareto tail. ExGAN is the closest precedent for the last element, since both models take extremeness as an input. ExGAN generates samples at a requested level of extremeness; Tailrace predicts a distribution over severity from the recent past and integrates over it. The generalised Pareto law is the limit distribution of exceedances over a high threshold under broad conditions (Balkema & de Haan, 1974; Pickands, 1975). Applying it to the residuals of a conditional model follows McNeil and Frey (2000).

A separate line of work puts heavy tails in the output distribution. Toto, a foundation model, predicts a mixture of Student-t distributions (Cohen et al., 2025), DeepLévy a mixture of stable laws (Yang Y. et al., 2026), and Dumitrescu et al. (2026) forecast densities of locally explosive series. These model one time step at a time or its marginal, whereas Tailrace generates the path jointly.

## 2.3 Time-series foundation models

TimesFM introduced a decoder-only transformer over patches of a series (Das et al., 2023). Others tokenise values (Ansari et al., 2024), train across frequencies and domains (Woo et al., 2024; Goswami et al., 2024), forecast with lag features (Rasul et al., 2023), or use mixtures of experts (Shi et al., 2024). Sundial generates forecasts with a flow-matching objective (Liu et al., 2025), and Chronos-2 adds multivariate inputs and covariates (Ansari et al., 2025). TimesFM 3.0, our main external comparison, has 330 million parameters and produces the full horizon in one pass (Jain & Sen, 2026).

Independent studies are more reserved. Karaouli et al. (2025) question how far zero-shot ability extends beyond the pretraining domain. In simulations, Ebrahim et al. (2026) find that neither TimesFM 3.0 nor classical models dominate. On severe geomagnetic storms, the TimesFM 3.0 median tracked the event but its bands were about five times wider than the observed range (Bhaduri, 2026c). The wider literature gives similar warnings: simple methods have matched or beaten elaborate ones in general forecasting (Makridakis et al., 2018; Zeng et al., 2022).

## 2.4 Topological data analysis and topology-conditioned generation

Persistent homology records the features of a shape that survive across scales (Edelsbrunner et al., 2002; Carlsson, 2009). Its summaries are stable under small perturbations of the input (Cohen-Steiner et al., 2007). For a time series it can be applied in two ways. A delay embedding turns the series into a point cloud whose loops reflect periodicity (Perea & Harer, 2015), an approach also used to describe financial crashes (Gidea & Katz, 2018). Alternatively, the *sublevel sets* of the series itself give a hierarchy of troughs, each with a persistence that measures its prominence. PHINN uses the first approach and PHINN-2 the second.

Topological summaries have entered neural networks as input layers (Hofer et al., 2017; Carrière et al., 2019), as regularisers of a latent space (Moor et al., 2019), and as objectives or processes for generative models (Gupta et al., 2024; Khilar, 2026). Most of this work asks whether the output has the intended topology. We ask a different question: whether knowing the topology makes a *forecast* better.

## 2.5 The PHINN family

Table 1 lists the work on which this paper builds. PHINN introduced topology-conditioned flow matching for rare events and reported large gains in topological fidelity, with tail coverage similar to that of jump-diffusion models (Yusuf et al., 2026). PHINN-EEG proposed the approach for sleep EEG; the performance figures in that paper are projections and not measured results (Takahashi et al., 2026). A pre-registered test then found that topological features classified dream reports above chance in non-REM sleep but added nothing detectable to spectral features (Bhaduri, 2026d).

PHINN-2 was developed for the recovery phase of geomagnetic storms (Bhaduri, 2026a). It has since been applied to maritime traffic (Bhaduri & Yusuf, 2026a) and to asset prices (Bhaduri & Yusuf, 2026b). Each of these studies included a severity-only variant, so the model we call Tailrace has direct relatives. We return to their results in Section 7.

**Table 1.** The PHINN family and related preprints.

| Study | Domain | Role of topology | Finding relevant here |
| --- | --- | --- | --- |
| Yusuf et al. (2026), PHINN | Finance, epidemiology, multi-modal | Betti curves as condition; landscape loss | Better topological fidelity than baselines |
| Takahashi et al. (2026), PHINN-EEG | Sleep EEG | Betti curves for classification and synthesis | Proposal; performance figures are projections |
| Bhaduri (2026d) | Sleep EEG | Loop features of delay embeddings | No detectable gain over spectral features |
| Bhaduri (2026a), PHINN-2 | Geomagnetic storms | Skeleton of persistent troughs, with a gate | Skeleton helped at one of two thresholds |
| Bhaduri (2026c) | Geomagnetic storms | Persistence fingerprint used for evaluation | TimesFM 3.0 bands about five times too wide |
| Bhaduri & Yusuf (2026a) | Maritime traffic | Skeleton of peaks and troughs, with a gate | Mixed over four events |
| Bhaduri & Yusuf (2026b) | Stocks, commodities, GPU compute | Skeleton of peaks and troughs, with a gate | No component passed a corrected ablation test |
| This paper, Tailrace | Sleep EEG | None | Removing the skeleton improved the tail score |

## 2.6 Forecasting and generating EEG

Parametric models of EEG have a long history, with the autoregressive (AR) model as the standard choice (Pardey et al., 1996). AR forecasts are still used to time stimulation to the phase of an ongoing rhythm (Chen et al., 2013), and closed-loop designs of this kind matter in sleep, where sounds timed to the slow oscillation can strengthen memory (Ngo et al., 2013), and in brain stimulation (Zrenner et al., 2018). Pankka et al. (2025) showed that a WaveNet forecasts resting-state theta and alpha activity more accurately than AR over 150 ms, and a later model does so fast enough for real-time use (Pankka et al., 2026). These studies concern narrow-band signals and short horizons. Tailrace forecasts a broadband sleep signal one second ahead and is scored on its troughs.

Pretrained EEG models mainly target classification (Kostas et al., 2021; Jiang et al., 2024), although at least one includes forecasting (Shi E. et al., 2024). Generative models have been used to synthesise EEG, first with adversarial networks (Hartmann et al., 2018) and later with diffusion (Tosato et al., 2023).

There are good reasons to expect heavy tails in this signal. Cortical fluctuations depart from Gaussian statistics (Freyer et al., 2009; Roberts et al., 2015), and in sleep the amplitude distribution changes with sleep stage (Metzner et al., 2021). The deep negative half-wave of the slow oscillation, which travels across the cortex (Massimini et al., 2004), is the most familiar example of an extreme trough.

### 2.7 Evaluating forecasts of extremes, and ablations

A proper scoring rule rewards honest probabilities (Gneiting & Raftery, 2007), and a good forecast is as sharp as possible while remaining calibrated (Gneiting et al., 2007). Restricting the evaluation to cases where an extreme occurred breaks this property and favours models that always predict disaster, the *forecaster's dilemma* (Lerch et al., 2017). Threshold weighting avoids the problem by weighting *values* and not selecting *outcomes* (Gneiting & Ranjan, 2011; Allen et al., 2023). We use the threshold-weighted form of the continuous ranked probability score (CRPS; Matheson & Winkler, 1976).

Ablation is the usual way to attribute a gain to a component. Lipton and Steinhardt (2018) list failure to identify the source of empirical gains among the troubling habits of the field. Reported advances have also shrunk or vanished when baselines were properly tuned (Melis et al., 2017; Ferrari Dacrema et al., 2019). Pre-registration addresses a related problem by separating prediction from postdiction (Nosek et al., 2018). Here the ablation itself was registered, with a stated direction, which made an unfavourable answer hard to ignore.

### 2.8 Gap

In our searches we found no earlier work that combines a predicted extreme-value severity with Student-t flow matching for forecasting, and none that tests topological conditioning of a forecaster by a registered ablation. The search was not a systematic review.

## 3. The Tailrace model

Let $c$ be the recent past (the context) and $y = (y_1, \ldots, y_H)$ the future path, both centred on the context mean and divided by the context standard deviation. Tailrace produces samples of $y$ given $c$ in three steps: draw a severity, generate a path of that severity, and check its depth (Figure 1). Settings are those used for EEG, with $H = 64$ samples at 64 Hz.

### 3.1 Severity

The severity is the depth of the deepest trough in the horizon, with a floor of 0.2:

$$s = \max(-\min_t \, y_t, \; 0.2) \tag{1}$$

Its logarithm is predicted by ridge regression on eleven features of the context, $\varphi(c)$: an intercept; the log standard deviation of the last 16, 32, 64, 128 and 256 samples; the last value, its square, and the recent slope; the depth of the lowest point in the last second; and the mean of the last half second. The severity is then

$$s = e \exp(\beta^T \phi(c)), \qquad e \sim F_e \tag{2}$$

The residual distribution $F_e$ is empirical below its 95% quantile $u$. Above it, the exceedances follow a generalised Pareto distribution,

$$P(e - u > z \mid e > u) = (1 + \xi z/\sigma)^{-1/\xi} \tag{3}$$

On the EEG training data the fit gave $\xi = 0.49$ and $\sigma = 0.40$, a heavy tail. Severities for one forecast are drawn by stratified sampling, so that 100 paths cover the distribution evenly, including its tail.

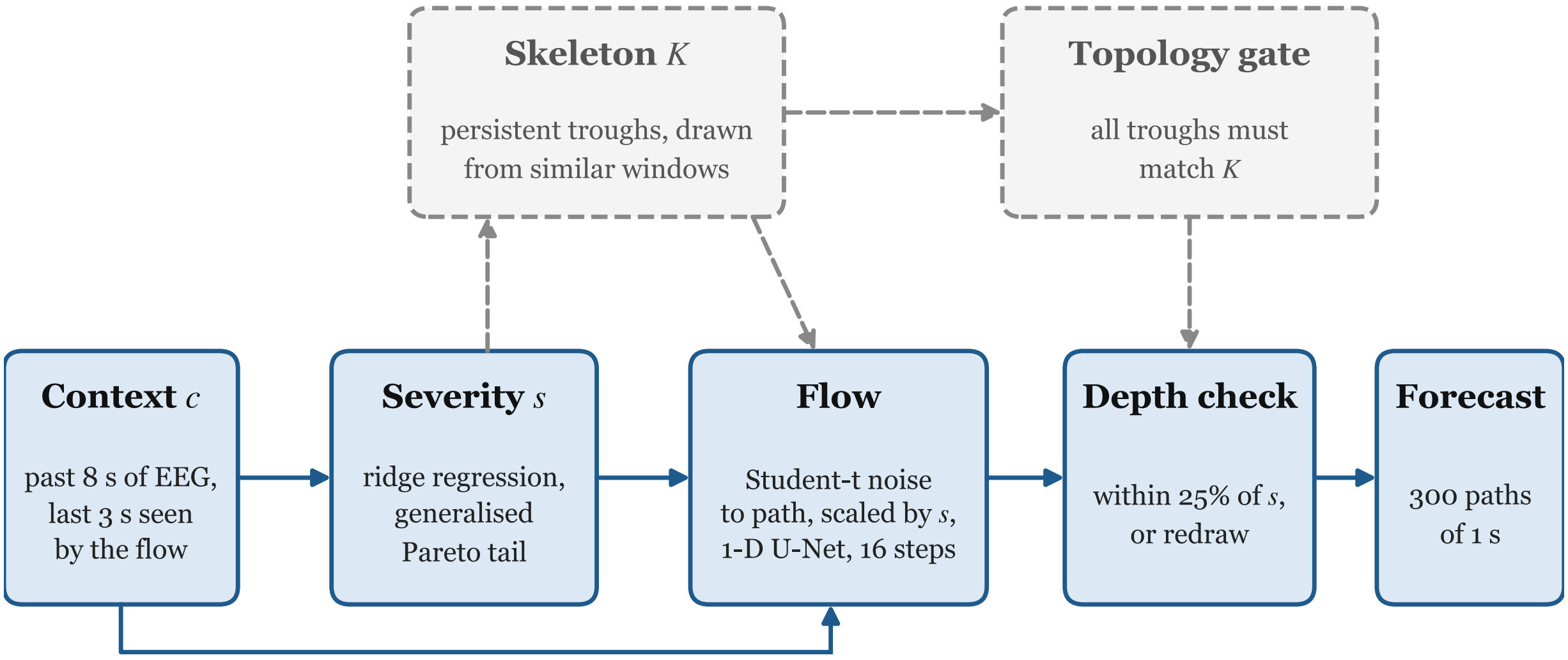

**Figure 1.** Tailrace (solid) and the parts of PHINN-2 that it omits (dashed). In PHINN-2 the skeleton is drawn given the severity, conditions the flow, and defines the gate.

### 3.2 Severity scaling and marginal transform

The training window $w$ joins the last 3 s of context (192 samples) to the horizon (64 samples). It is divided by the severity, so every horizon trough deeper than the floor has a depth of exactly one. The network therefore learns the *shape* of a path relative to its extreme, and depths beyond the training record are reached by scaling and not by extrapolation of the network.

The scaled values are mapped to a Laplace scale by a monotone transform $T$. It uses the empirical distribution between the 2% and 98% quantiles and fitted generalised Pareto tails beyond them ($\xi = 0.40$ in the lower tail and 0.44 in the upper).

### 3.3 Flow matching from Student-t noise

Write $x_1 = T(w/s)$ for a transformed window and $x_0$ for noise with independent Student-t entries with $\nu = 5$ degrees of freedom. On the straight path between them,

$$x_r = (1 - r)\, x_0 + r\, x_1, \qquad r \sim U(0, 1) \tag{4}$$

a network $v_\theta$ is trained to predict the velocity $x_1 - x_0$:

$$L(\theta) = E\ \ell_5\,(v_\theta(x_r,\ r,\ x_1^{pre},\ s,\ a) - (x_1 - x_0)) \tag{5}$$

Here $x_1^{\text{pre}}$ is the known 3 s prefix, $a$ is the log standard deviation of the last second of context, and $\ell_5$ is the Huber loss (Huber, 1964) with threshold 5, averaged over the horizon only. The Huber loss limits the influence of the large targets that heavy-tailed noise produces. Training windows are sampled with probability proportional to $1 + s$, so deep troughs are seen more often. Because $s$ is an input to the network, this changes how well each severity is learned and not the conditional distribution being targeted.

The network is a one-dimensional U-Net (Ronneberger et al., 2015) with three down-sampling stages, 64 channels and dilated convolutions. Flow time, severity and recent amplitude enter by feature-wise modulation (Perez et al., 2017). It has 541,057 parameters. Training uses AdamW (Loshchilov & Hutter, 2017) for 12,000 steps with a batch of 512, a one-cycle learning rate peaking at $10^{-3}$ (Smith & Topin, 2017), and an exponential moving average of the weights.

### 3.4 Sampling

Sampling integrates the velocity field from $r = 0$ to 1 in 16 Euler steps. At every step the prefix is placed on its exact path between its noise and its known value, so the horizon always sees a past that is consistent with the data. The result is mapped back by $T^{-1}$ and multiplied by $s$.

A path is accepted if its depth agrees with the severity it was asked for, that is, if $|\min_t y_t/s + 1| \leq 0.25$. Otherwise it is redrawn, at most three times. This check is rarely needed: 0.6% of first draws failed it, and about one path in 10,000 was kept after failing every time.

Three networks trained from different seeds contribute 100 paths each. The pooled 300 paths are the forecast. One spread multiplier is tuned on development data; for Tailrace the best value was 1.00, so its paths are used as generated.

### 3.5 What was removed from PHINN-2

PHINN-2 adds a skeleton $K$: the deepest trough and up to three further troughs whose persistence in the sublevel-set filtration is at least 0.3, each with its depth, persistence and time. At forecast time $K$ is drawn from training windows that are similar in severity, last value and slope. A DeepSets encoder (Zaheer et al., 2017) passes it to the U-Net, and the gate compares all troughs of a generated path with $K$. Tailrace removes the skeleton, its prior and its encoder, and reduces the gate to the depth check. This saves 16,960 parameters (3%). The two models share everything else, but each has its own tuned spread multiplier (0.95 for PHINN-2). The comparison therefore concerns topological conditioning as a package and not the skeleton or the gate alone.

## 4. Why a latent skeleton need not help

The two models represent the same target, the distribution of $y$ given $c$. Tailrace writes it as an integral over severity:

$$p(y \mid c) = \int p(y \mid s, c) \; p(s \mid c) \; ds \tag{6}$$

PHINN-2 adds an integral over the skeleton:

$$p(y \mid c) = \iint p(y \mid s, K, c) \; p(K \mid s, c) \; p(s \mid c) \; dK \, ds \tag{7}$$

By the law of total probability these are equal when every factor is exact. $K$ is not observed at forecast time. It is a function of the future, and a $K$ sampled from its prior carries no information about $y$ beyond what $c$ already holds. The expected value of a proper score is optimised by the true conditional distribution, so **with exact components the skeleton cannot improve the expected score**. Any benefit must come from making the learning problem easier: $p(y \mid s, K, c)$ may be simpler to approximate than $p(y \mid s, c)$.

Against that possible benefit stand three costs.

1. **Prior error.** $p(K \mid s, c)$ must be estimated. PHINN-2 uses a kernel over neighbouring training windows. If this prior is too broad, too narrow or insensitive to the context, the error passes directly into the forecast.
2. **Realisation error.** The network must produce the skeleton it is given. On the test data 81% of PHINN-2's first draws failed the gate, and 55% of its paths still failed after three redraws and were kept.
3. **Selection.** Redrawing changes the distribution. Accepted paths follow a law proportional to $p_\theta(y \mid s, K, c)$ multiplied by the acceptance indicator. This favours paths that are easy to match, which need not be the likely ones.

The same argument applies to severity, which is also a latent function of the future. The difference is one of difficulty. Severity is a single number with a regular distribution that a regression can estimate, and it enters the model through exact scaling. A skeleton is a set of up to four troughs with twelve coordinates.

The argument does not say that a skeleton always hurts. Where training data are few and events share a characteristic form, the easier learning problem could outweigh the costs. It says that the burden of proof lies with the added structure. We did not measure the three costs separately, so they are candidate explanations and not findings.

## 5. Evaluation

### 5.1 Data and task

We used the DREAM database, a collection of sleep EEG recorded before awakenings (Wong et al., 2025). Five datasets (1,429 recordings) served for development. Six others (858 recordings, 131 participants) were held back for testing, and one recording among them was too short to forecast. Signals were filtered causally to 0.5–25 Hz, so that no filter leaked the future into the context, and sampled at 64 Hz. For three channels per recording, up to 15 forecasts were made in the last 30 s before awakening, each one second long and based on the preceding 8 s. This gave 38,314 forecasts. All models were scored on the same ones.

### 5.2 Models compared

- **PHINN-2**, as described in Section 3.5.
- **TimesFM 3.0**, zero-shot, with the full 8 s of context. It outputs deciles; values beyond the outer deciles follow a Student-t shape. Its spread and tail shape were tuned on the development data. An untuned version is also reported.
- **AR(16)**, fitted to each context by the Yule–Walker equations, with Gaussian forecasts.

Tailrace and PHINN-2 were trained on 195,734 windows from the development participants. The training settings were chosen for PHINN-2, and Tailrace inherited them without a search of its own.

### 5.3 Scores and inference

The main score is the threshold-weighted CRPS for the lower tail,

$$\mathrm{twCRPS}(F, y) = \int_{-\infty}^{\tau} (F(z) - 1\{y \le z\})^2 dz \tag{8}$$

where $\tau = -2.17$ is the 2.5% quantile of outcomes in the development training windows. The unweighted CRPS is secondary. Scores were averaged within participant. For each dataset we took the log ratio of the participant-mean scores of two models, and averaged it over datasets with equal weight. Intervals come from 10,000 bootstrap resamples of participants within datasets.

### 5.4 Registered and exploratory parts

The protocol was published before any tuning. It contained three forecast hypotheses, all about PHINN-2: that it beats TimesFM 3.0 (H1), AR(16) (H2), and its own version without topology (H3), with Holm correction (Holm, 1979) across the three. **H3 is the only registered test that involves Tailrace directly.** Comparisons of Tailrace with TimesFM 3.0 and AR(16) were computed afterwards from the frozen score files. They are exploratory, and we report intervals without $p$-values. Deviations from the protocol, all made before any test forecast, concerned batch sizes, handling of one short recording, and recovery from three machine failures. They are logged in the repository.

## 6. Results

### 6.1 The registered ablation

H3 was not supported. PHINN-2's tail score was 1.4% higher than Tailrace's (95% interval +1.0% to +1.8%; one-sided Holm-adjusted $p = 1.000$ for the registered direction). The interval lies wholly on the side of the simpler model, and the sign was the same in all six datasets (Figure 2). H1 and H2 were supported: PHINN-2's tail score was 4.2% below that of TimesFM 3.0 (−6.3% to −2.4%) and 2.7% below that of AR(16) (−3.7% to −1.9%). Since the version without topology did at least as well, these gains cannot be credited to topology.

The result was not a surprise at the time of testing. On development data, Tailrace already led PHINN-2 on the tuning criterion (0.953 against 0.967, relative to AR(16)). The test was run as registered.

### 6.2 Exploratory comparisons

Tailrace had the lowest mean score of the five forecasts on both measures (Table 2). Its tail score was 5.5% below that of the tuned TimesFM 3.0 and 4.0% below that of AR(16) (Table 3). The advantage was larger for the CRPS than for the tail. It held in all six datasets for every comparison, but in dataset 15 it was only 0.5% to 1.4%. The pattern was similar in non-REM and REM sleep.

**Table 2.** Mean scores over the six test datasets (lower is better), with the mean predicted probability of a value below $\tau$. The observed frequency was 2.81%.

| Model | Tail score (×1000) | CRPS | Predicted probability below $\tau$ |
| --- | --- | --- | --- |
| **Tailrace** | 28.4 | 0.543 | 2.42% |
| PHINN-2 | 28.8 | 0.560 | 2.13% |
| AR(16) | 29.7 | 0.585 | 1.54% |
| TimesFM 3.0, tuned | 30.2 | 0.587 | 2.44% |
| TimesFM 3.0, untuned | 30.4 | 0.587 | 2.39% |

**Table 3.** Tailrace compared with each model: difference in score, 95% interval, and number of participants for whom Tailrace scored better. Negative differences favour Tailrace. The PHINN-2 tail comparison in all sleep stages is the registered H3 with its sign reversed; the rest are exploratory.

| Score | Compared with | Difference | 95% interval | Participants better |
| --- | --- | --- | --- | --- |
| Tail, all stages | PHINN-2 | −1.3% | −1.8% to −1.0% | 90 of 131 |
| Tail, all stages | AR(16) | −4.0% | −5.2% to −3.0% | 97 of 131 |
| Tail, all stages | TimesFM 3.0, tuned | −5.5% | −7.7% to −3.6% | 97 of 131 |
| CRPS, all stages | PHINN-2 | −3.0% | −3.2% to −2.7% | 123 of 131 |
| CRPS, all stages | AR(16) | −7.1% | −7.7% to −6.5% | 127 of 131 |
| CRPS, all stages | TimesFM 3.0, tuned | −7.5% | −8.1% to −6.8% | 123 of 131 |
| Tail, non-REM | PHINN-2 | −1.4% | −1.9% to −0.9% | 67 of 98 |
| Tail, non-REM | AR(16) | −4.8% | −6.7% to −3.1% | 72 of 98 |
| Tail, non-REM | TimesFM 3.0, tuned | −7.4% | −11.2% to −3.7% | 76 of 98 |
| Tail, REM | PHINN-2 | −2.1% | −3.3% to −0.9% | 44 of 64 |
| Tail, REM | AR(16) | −5.4% | −8.0% to −2.5% | 43 of 64 |
| Tail, REM | TimesFM 3.0, tuned | −5.0% | −7.4% to −2.3% | 39 of 64 |

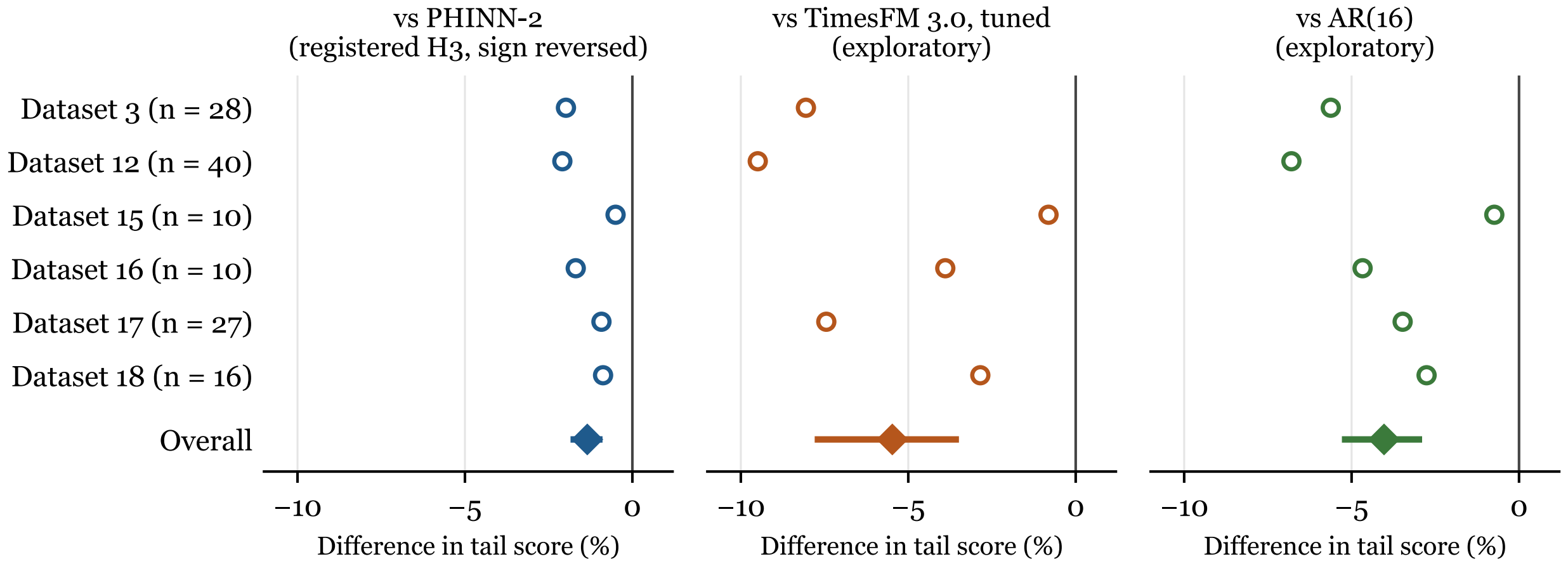

**Figure 2.** Difference in tail score between Tailrace and each comparison model, by test dataset and overall. Points left of zero favour Tailrace. Bars are 95% bootstrap intervals for the overall estimate.

### 6.3 Tail calibration

Values below $\tau$ made up 2.81% of the outcomes. Tailrace gave them a mean probability of 2.42%, closer than PHINN-2 or AR(16) and about the same as TimesFM 3.0, but still too low. Every model underestimated the frequency of deep troughs. The threshold was set on development data, so part of this gap may reflect a shift between datasets. Tailrace's 10–90% intervals were also the narrowest of the models tested. Its lower CRPS shows that this sharpness was on balance worth having, but it leaves less margin in the tail.

# 7. Discussion

## 7.1 What Tailrace is

Tailrace is a small generative forecaster that treats an extreme as a *size* to be predicted and a *shape* to be generated. Three ideas carry it: an extreme-value model of severity, exact scaling by that severity, and flow matching from heavy-tailed noise. None is new alone. The contribution is their combination in a forecaster, together with evidence that a further component thought to be central was not needed on this task.

We have not shown that each remaining part is needed. The registered study removed only the topology. In the geomagnetic study, replacing Student-t noise with Gaussian noise changed the deep-tail score by an amount whose interval included zero, and removing the generalised Pareto marginals *lowered* the average scores while covering fewer of the storm minima (Bhaduri, 2026a). The next step is to put Tailrace through the same test that PHINN-2 failed here.

## 7.2 When does topology help?

Four studies have now compared a model of this type with and without its skeleton (Table 4). Their answers differ.

**Table 4.** Effect of adding the skeleton and its gate to a severity-conditioned model.

| Domain | Test | Effect of the skeleton | Reading |
|---|---|---|---|
| Geomagnetic storms (Bhaduri, 2026a) | 5 held-out storms; not registered | Tail score at −100 nT improved by 0.95 nT (0.21 to 1.88); at −250 nT the interval included zero | Helped |
| Red Sea shipping (Bhaduri & Yusuf, 2026a) | 4 events; not registered | Better on the one event after the training period (CRPS 3.51 against 5.97); worse on three earlier events | Unsettled |
| Stocks, commodities, GPU compute (Bhaduri & Yusuf, 2026b) | Registered ablation | Effects below 0.5%; none passed correction | Not shown |
| Sleep EEG (this study) | Registered ablation, 131 participants | Tail score worse by 1.4% (+1.0% to +1.8%) | Slightly harmful |

The two studies with some evidence of a benefit had four or five events and were not registered; the two registered ones found none. One explanation is chance and flexibility in small studies. Another is that the skeleton helps where Section 4 says it might: a geomagnetic storm has a characteristic course of onset, main phase and recovery, and few examples exist to learn it from, whereas one second of sleep EEG has many forms and hundreds of thousands of training windows. The present data cannot separate these explanations. A direct test would vary the size of the training set in one domain and see whether the benefit of the skeleton shrinks as data grow.

The studies also differ in their skeletons, gates and scores, and all come from one research group. Table 4 is a summary and not a meta-analysis.

## 7.3 Topology as description and as condition

Nothing here shows that topology is absent from EEG or useless for describing it. In an earlier registered test, sleep recordings had more loop structure than matched linear surrogates (Bhaduri, 2026d). A structure can be real and still add nothing to a forecast, because the context already contains whatever is predictable about it. The two EEG studies agree on this point: topology was present, and it added nothing detectable to simpler descriptions of the signal.

### 7.4 Limitations

- **Selection.** Tailrace became the subject of this paper because it did well. Its comparisons with TimesFM 3.0 and AR(16) were chosen after the results and need confirmation on new data.
- **Unequal footing.** Tailrace was trained on EEG from related datasets, whereas TimesFM 3.0 was used zero-shot. The comparison is between two ways of using a model, and does not show which architecture is better.
- **Few and simple baselines.** We did not compare Tailrace with a WaveNet, another diffusion or flow-matching forecaster, or a fine-tuned foundation model.
- **Small effects.** The gains are a few per cent of a statistical score. We have not tested whether they matter for a practical use such as timing stimulation.
- **Narrow task.** Forecasts covered one second, up to three channels taken one at a time, and lower-tail events only.
- **Marginal evaluation.** Scores were computed at each time step and averaged. They do not test whether whole paths are realistic.
- **Calibration.** Tail probabilities were too low.
- **Dream reports.** The registered study also asked whether forecast features predict dream reports, and found no support for this with PHINN-2 or TimesFM 3.0. Tailrace features were not tested.

## 8. Conclusion

Tailrace forecasts extremes by predicting how severe the next one will be and generating a path to match, with heavy tails at each stage. On six sleep EEG datasets it scored slightly better than the topology-conditioned model from which it was cut, against the registered expectation, and in exploratory comparisons better than a zero-shot foundation model and a classical autoregression. The practical lesson is about order of work. A severity-only model is simpler, and its few parts are easier to check. It should be built first, and topological structure added only where it earns its place in a registered test.

## Declarations

**Data and code.** EEG recordings are available from the sources listed in the DREAM registry (doi:10.26180/22133105) and are not redistributed. The protocol is at doi:10.5281/zenodo.25564590. Code, tuned settings, results and the exploratory script are in the repository `jaybhaduri/PHINN-2-DREAM`, which is private at the time of writing and is to be made public. In the code, Tailrace is the configuration `use_K=False` (arm `noK`). TimesFM 3.0 was used under its non-commercial licence.

**Competing interests.** J.B. developed PHINN-2, from which Tailrace is derived. J.B. and E.Y. are authors of PHINN preprints cited here. All authors are affiliated with CapaCloud Corp.

**Ethics.** The study analysed existing, publicly shared recordings and collected no new data from participants.

**Use of AI.** Claude Code (Anthropic, Claude Opus 5.6) wrote the analysis code, searched the literature and drafted this paper under J.B.'s direction. The authors take responsibility for the content. The AI is not an author.

**Disclaimer.** The name "Tailrace" was chosen by Claude Code (Anthropic, Claude Opus 5.6) when J.B. asked it to name the version of PHINN-2 without topology. This was after the registered results were known. The name does not appear in the pre-registration, and it does not imply that a new model was predicted to perform well.